\documentclass[letterpaper]{article} 
\usepackage{aaai2027}  
\usepackage[hyphens]{url}  
\usepackage{graphicx} 
\usepackage{natbib}  
\usepackage{caption} 
\usepackage{algorithm}
\usepackage{algorithmic}
\usepackage{amsmath}
\usepackage{amssymb}
\usepackage{amsmath}
\usepackage{amssymb}
\usepackage{booktabs}
\usepackage{multirow}
\usepackage{newfloat}
\usepackage{listings}
\DeclareCaptionStyle{ruled}{labelfont=normalfont,labelsep=colon,strut=off} 
\floatstyle{ruled}
\newfloat{listing}{tb}{lst}{}
\floatname{listing}{Listing}

\usepackage{booktabs}

\title{Structure-Centric Event Representation for Event-Mask-Annotation-Free Instance Segmentation}

\nocopyright %
\title{Structure-Centric Event Representation for Event-Mask-Annotation-Free Instance Segmentation}
\author {
    Zongze Wu,
    Chao Qu,
    Jingyuan Zhang,
    Baofeng Jia,
    Xiaoyu Chen\corresponding,
    Jing Han\corresponding
}
\affiliations {
    Jiangsu Key Lab of Visual Sensing and Intelligent Perception, Nanjing University of Science and Technology, China\\
    zongze0907@gmail.com
}

\begin{document}

\maketitle

\begin{abstract}
The sparse and asynchronous nature of event streams makes dense annotation difficult, leading to a persistent shortage of labeled data for supervised event segmentation. Event-Mask-Annotation-Free (EMAF) learning offers a promising alternative, yet existing methods either reconstruct pseudo-images or transfer knowledge directly to event voxels. The former often introduces artifacts and suppresses high-frequency structures, while the latter suffers from representation mismatch with pretrained image models. To address this bottleneck, we propose a representation-oriented transfer framework for EMAF event segmentation. Instead of recovering dense appearance, we learn a contour-dominant event structural map supervised by RGB high-frequency cues during distillation. This representation preserves sparse event contours, avoids reconstruction-induced hallucination and information loss, and better matches the structural priors of the Segment Anything Model (SAM). To further improve cross-modal compatibility, we introduce spatial prior adaptation and sparse token alignment within the distillation pipeline. Extensive experiments show that our method consistently outperforms reconstruction-based and voxel-based transfer paradigms while maintaining competitive parameter efficiency. (Figure~\ref{fig:intro1}).

\end{abstract}


\section{Introduction}

Event cameras have emerged as a promising visual sensing modality owing to their ultra-high temporal resolution, wide dynamic range, and low power consumption. By asynchronously recording per-pixel brightness changes, they can operate robustly under high-speed motion and extreme illumination, thereby overcoming several fundamental limitations of conventional frame-based cameras \cite{gallego2020event}. Consequently, exploiting the rich spatiotemporal information encoded in event streams for high-level visual understanding has attracted increasing attention.

\begin{figure}[]
\centering
\includegraphics[width=\columnwidth]{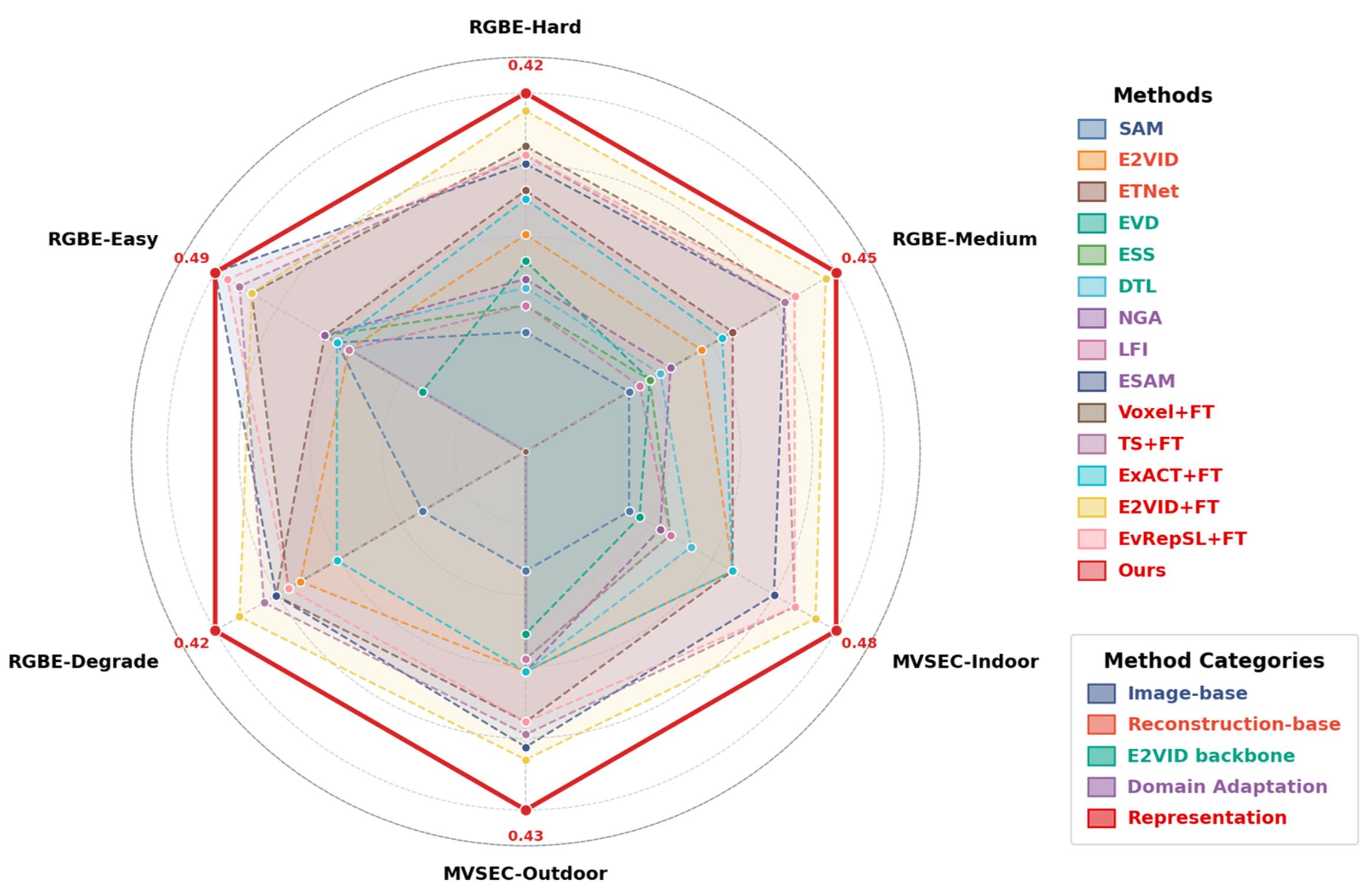}
\caption{Radar-chart comparison of different transfer paradigms for event segmentation. FT denotes fine-tuning representative embedding schemes within our framework.}
\label{fig:intro1}
\end{figure}

Despite these advantages, event-based instance-level perception, such as instance segmentation, remains severely limited by the scarcity of annotated data \cite{wu2024leod,cho2024finding}. Unlike RGB images, event streams are sparse, asynchronous, and lack intuitive visual appearance, making dense annotation difficult without auxiliary sensors or costly post-processing pipelines. As a result, training fully supervised event segmentation models at scale is challenging.

To reduce the reliance on event annotations, recent studies have explored transferring knowledge from pretrained image models to the event domain \cite{Chen_2024_CVPR,bartolomei2025depth,yao2024sam}. However, such transfer remains largely constrained by the input representation interface. Direct adaptation to event voxels faces a substantial gap between dense RGB appearance and sparse polarity-driven responses, while reconstruction-recognition methods convert events into pseudo-intensity images to mimic RGB inputs \cite{rebecq2019high,zou2021learning,cho2023label,zheng2024eventdance}. Although seemingly compatible with image models, reconstruction may introduce artifacts, hallucinate unreliable appearance, and suppress event-native high-frequency structures that are crucial for segmentation.

\begin{figure}[t]
\centering
\includegraphics[width=\columnwidth]{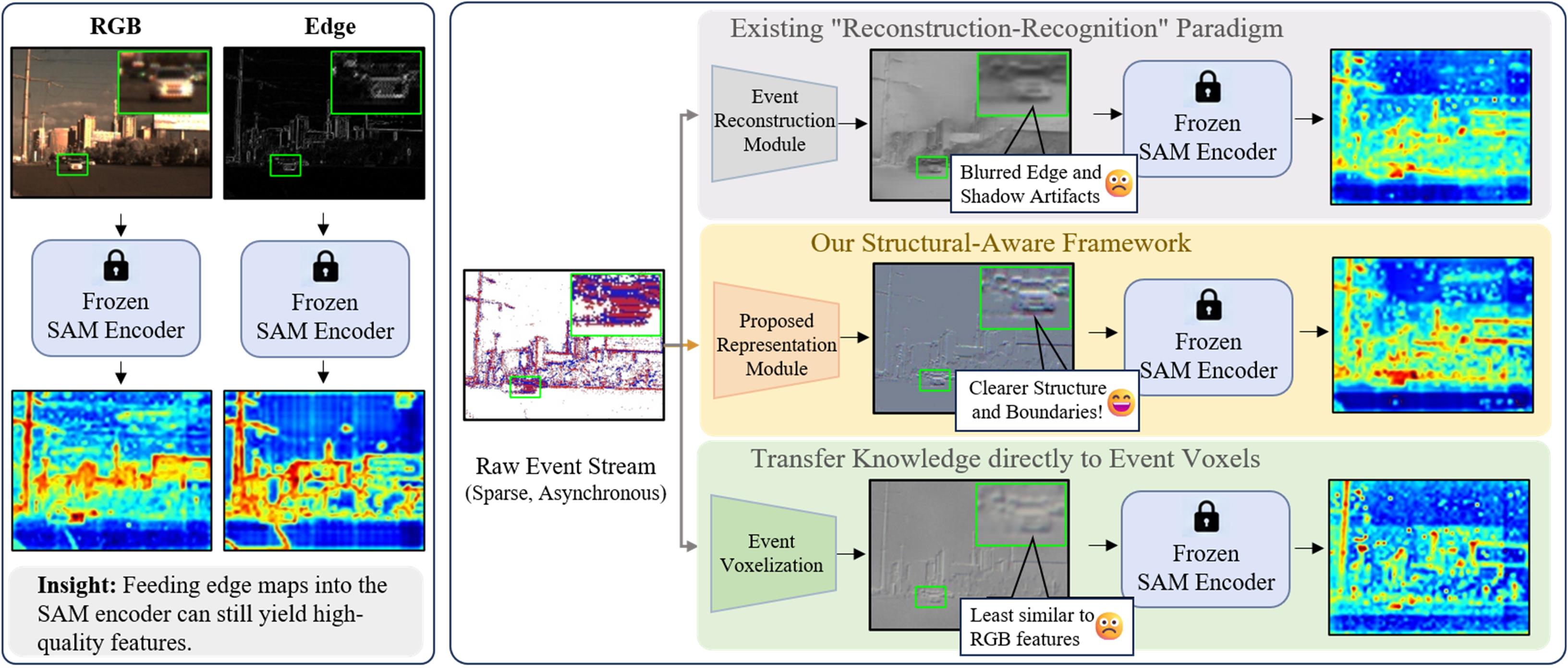}
\caption{Motivation. Left: SAM encoder features under RGB and edge-map inputs. Right: Comparison of reconstruction-based, structure-oriented, and event-voxel representations.
}
\label{fig:intro}
\end{figure}

This issue becomes more critical when transferring vision foundation models \cite{naseer2021intriguing,lin2024learning,burgert2026imagenet} such as the Segment Anything Model (SAM). Although SAM is pretrained on dense RGB images, its transferable prior is not limited to appearance. As shown in Figure~\ref{fig:intro} (left), SAM can still produce meaningful intermediate features from sparse edge-dominated inputs, indicating its sensitivity to object-level geometry and contours. This suggests a different transfer interface: rather than matching RGB appearance, events should be aligned with SAM through geometry and contours, which are naturally emphasized by event responses.

Motivated by this observation, we propose a representation oriented transfer framework for EMAF event instance segmentation. Instead of reconstructing dense pseudo-images, our method learns a structure-centric event representation supervised by RGB high-frequency components during distillation. This representation preserves contour-dominant event structures, avoids reconstruction-induced artifacts and high-frequency loss, and narrows the distribution gap to SAM priors. As illustrated in Figure~\ref{fig:intro} (right), this representation provides a more SAM-compatible input space than reconstructed images or event voxels.

To further improve cross-modal compatibility, we introduce Spatial Prior Adaptation and edge-guided Sparse Token Alignment into the distillation pipeline. The former enhances sparse structural responses and injects event-aware spatial priors into the frozen SAM encoder, while the latter projects dense RGB teacher tokens into the sparse event-token support before distillation. These modules enable effective knowledge transfer from RGB images to event streams while keeping the foundation encoder unchanged.

Our main contributions are summarized as follows:
\begin{itemize}
\item We formulate EMAF instance segmentation as a representation-oriented foundation-model transfer problem, emphasizing input compatibility before recognition.
\item We design a lightweight structure-centric event representation supervised by RGB high-frequency components, preserving contour cues while avoiding dense appearance reconstruction.
\item We introduce Spatial Prior Adaptation and edge-guided Sparse Token Alignment to bridge the residual distribution and token-density gaps between RGB and event features. Extensive experiments demonstrate strong overall performance, robustness, and parameter efficiency.
\end{itemize}

\section{Related Work}

\textbf{Event-based Segmentation and Foundation Transfer}. With the progress of cross-modal transfer \cite{chen2022vision,aguilar2020knowledge,hu2022lora}, transferring priors from mature image models has become an effective strategy for addressing the scarcity of event annotations.

Existing transfer paradigms still suffer from representation mismatch. Reconstruction-based methods \cite{rebecq2019high,stoffregen2020reducing,weng2021event} convert events into pseudo-intensity frames to interface with image models, but may introduce artifacts and weaken high-frequency structures. Methods based on reconstruction encoders \cite{wang2021evdistill,wang2021dual,sun2022ess} exploit latent priors, but fail to effectively bridge the distribution gap between event and image modalities, resulting in suboptimal feature alignment. Direct adaptation methods fine-tune image models on event voxels \cite{deng2021learning,cho2023learning,Chen_2024_CVPR}, but the sparse event distribution remains far from dense natural images, increasing the burden of cross-modal adaptation. Unlike these paradigms, our method focuses on learning a structure-compatible event representation that preserves contour cues while reducing the gap to image foundation models.

\textbf{Event Representation}. Existing representations, such as \cite{lagorce2016hots,zhou2021event,baldwin2022time,gao2024sd2event,yan2026omnievent}, are designed to encode event-domain properties including temporal dynamics, polarity changes, and local motion patterns. Although effective for event perception, they are not necessarily suitable for transferring pretrained image foundation models. In cross-modal distillation, representation compatibility with the pretrained backbone is as important as feature richness \cite{peng2019correlation,yang2022focal,pham2024frequency,zhang2025enhanced}. Complex event encodings may preserve modality-specific information but also increase the transfer burden. Therefore, we revisit event representation for foundation-model transfer and learn a structure-centric representation supervised by RGB high-frequency components, avoiding dense reconstruction while providing a more compatible input space for SAM-based distillation.

\section{Method}

\textbf{Problem Formulation.}
We study EMAF event instance segmentation, where no manual event-level mask annotations are used during training. Given paired RGB-event data $\mathcal{D}={(I_i,E_i)}_{i=1}^{N}$, RGB images are used only to provide image-domain teacher features and structural guidance, while inference relies on events alone. Unlike feature-level SAM adaptation methods that mainly inject event cues into pretrained image features \cite{yao2024sam,Chen_2024_CVPR,chen2022vision}, our goal is to first construct a SAM-compatible event input representation and then adapt only the residual feature gap. This requires the event representation to preserve segmentation-relevant structures while matching the input and feature priors of the frozen SAM encoder.

\begin{figure*}[t]
\centering
\includegraphics[width=\textwidth]{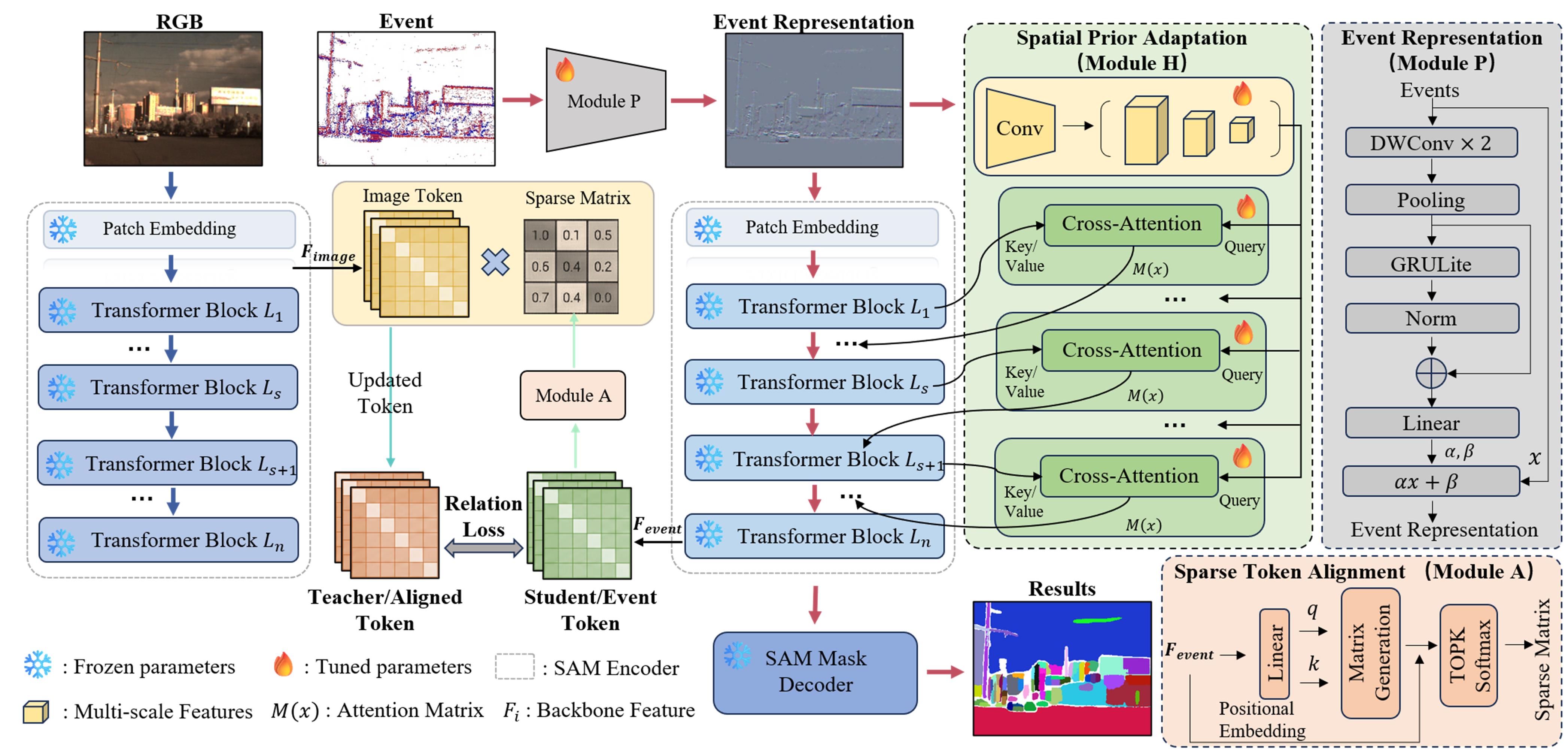}
\caption{Illustration of the training pipeline. Both the SAM encoder and decoder remain frozen throughout training. RGB images are processed by the SAM encoder to extract image tokens. In parallel, event data are transformed by Representation Module $P$ and fed into both the SAM backbone and a Spatial Prior Adaptation Module $H$. The latter injects event-aware features into the frozen backbone via attention-based modulation. The resulting event tokens serve as student tokens, while edge features guide the image tokens through a Sparse Token Alignment Module $A$ to form teacher tokens. Knowledge transfer from the RGB domain to the event domain is realized by minimizing the feature discrepancy between teacher and student tokens. Detailed implementations and parameter definitions are provided in the supplementary material.}
\label{fig:framework}
\end{figure*}

As shown in Figure~\ref{fig:framework}, our framework consists of three event-side components: an Event Representation Module $P$, a Spatial Prior Adaptation Module $H$, and a Sparse Token Alignment Module $A$. Given an event stream $E$, $P$ converts sparse asynchronous events into a structure-centric representation $R_E=P(E)$, which serves as a SAM-compatible event input. Since the frozen SAM encoder is pretrained on dense RGB images, $H$ injects lightweight spatial priors into intermediate encoder layers to improve compatibility with sparse event structures. In parallel, the paired RGB image $I$ is encoded by the same frozen encoder to obtain image-domain teacher tokens. Finally, $A$ converts dense teacher tokens into the sparse token space induced by events, enabling density-aware cross-modal distillation.

Let $F_{\mathrm{SAM}}$ denote the frozen SAM encoder. The image and event features are formulated as
\begin{equation}
\Phi_E = F_{\mathrm{SAM}}^{H}(R_E),
\quad
\tilde{\Phi}_I = A(F_{\mathrm{SAM}}(I),\Phi_E)
\label{eq:image_event_feature}
\end{equation}
where $\tilde{\Phi}_I$ and $\Phi_E$ are the aligned teacher tokens and student tokens, respectively, and $F_{\mathrm{SAM}}^{H}$ denotes the frozen SAM encoder augmented with trainable spatial prior adapters. The overall training objective is
\begin{equation}
\mathcal{L}_{\mathrm{total}}
=
\mathcal{L}_{\mathrm{align}}
+
\lambda \mathcal{L}_{\mathrm{struct}},
\label{eq:total_loss}
\end{equation}
where $\mathcal{L}_{\mathrm{align}}$ performs dense-to-sparse feature distillation, and $\mathcal{L}_{\mathrm{struct}}$ supervises the learned event representation using high-frequency RGB structures. During training, only the lightweight event-side modules are optimized, while the SAM encoder remains frozen.

\textbf{Structure-Centric Event Representation.} Reconstruction based transfer forces sparse events to recover dense visual appearance, which is unnecessary for segmentation and may introduce artifacts. Instead of treating event representation as a preprocessing choice, we learn a structure-centric representation as the transfer interface to SAM.

\begin{figure}[t]
\centering
\includegraphics[width=\columnwidth]{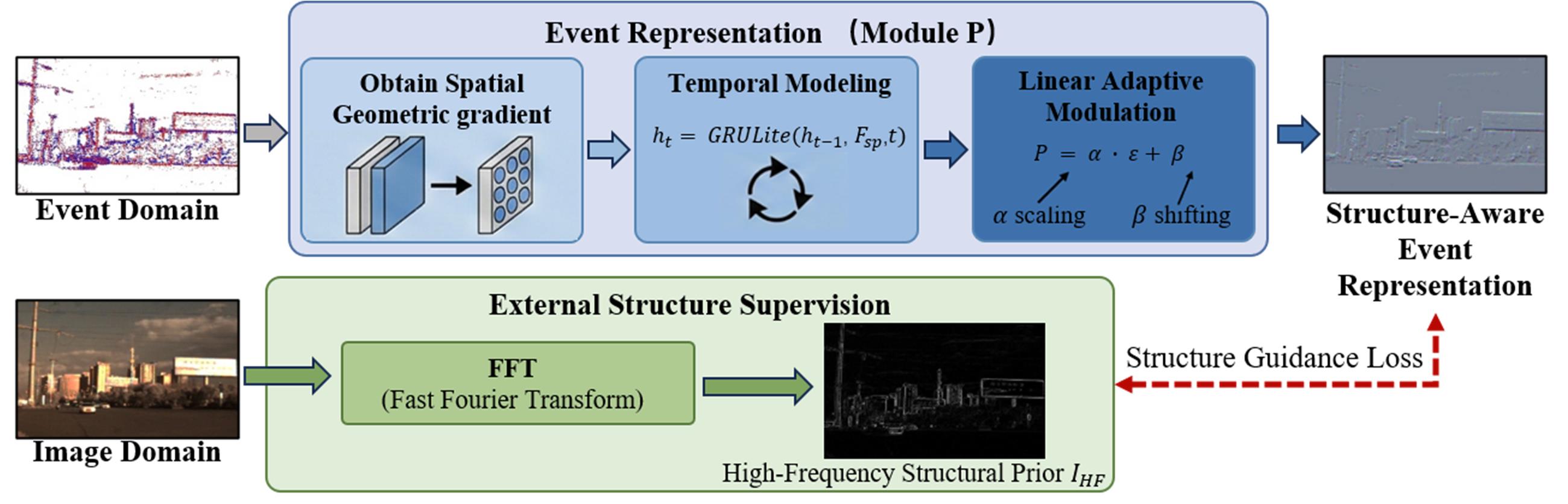}
\caption{Event Representation Module. Raw events are encoded into a structure-centric representation through spatial extraction, temporal modeling, and adaptive modulation.}
\label{fig:event_representation}
\end{figure}

Given an event stream $E={(x_k,y_k,t_k,p_k)}{k=1}^{K}$, we aggregate events into a spatiotemporal tensor $V_E \in \mathbb{R}^{C \times H \times W}$ by discretizing timestamps and encoding polarity responses. The representation module $P$ maps $V_E$ into a three-channel structural input:
\begin{equation}
R_E=P_{\theta}(V_E), \quad R_E \in \mathbb{R}^{3 \times H \times W}.
\end{equation}
Specifically, $P$ uses lightweight spatial convolutions to extract local event contours, a recurrent temporal aggregator to integrate short-term motion cues, and adaptive modulation to suppress noisy responses and emphasize structure-relevant events. The resulting $R_E$ preserves sparse boundary cues without reconstructing low-frequency RGB appearance, providing a more SAM-compatible input than event voxels or pseudo-intensity images.

To guide $R_E$ toward image-domain structural priors, we introduce high-frequency supervision from the paired RGB image. We extract a structural map from $I$ using a frequency-domain high-pass operator $\mathcal{F_H}(\cdot)$ and the projection $\psi$ maps the high-frequency map to the same channel and value range as $R_E$:
\begin{equation}
G_I = \psi(\mathcal{F_H}(I)).
\label{eq:high_frequency_map}
\end{equation}
The structural loss is defined as
\begin{equation}
\mathcal{L}_{\mathrm{struct}}
=
\left\|
R_E - G_I
\right\|_2^2
\label{eq:struct_loss}
\end{equation}
Unlike image reconstruction losses that supervise low-frequency appearance and texture, this loss mainly constrains high-frequency structural responses. Therefore, it encourages the event representation to emphasize contours and boundaries without hallucinating dense RGB appearance.

\textbf{Spatial Prior Adaptation.}
Although the proposed representation provides a more compatible input space for SAM, directly feeding event-derived structures into a frozen image encoder remains suboptimal. Event responses are sparse, polarity-driven, and concentrated around motion-induced contours, whereas SAM is pretrained on dense RGB images with different patch statistics. Different from adapter-style SAM transfer that mainly relies on intermediate feature injection, our $H$ serves as a residual event-aware interface after representation alignment. It reduces the remaining distribution gap without updating the pretrained backbone.

\begin{figure}[t]
\centering
\includegraphics[width=\columnwidth]{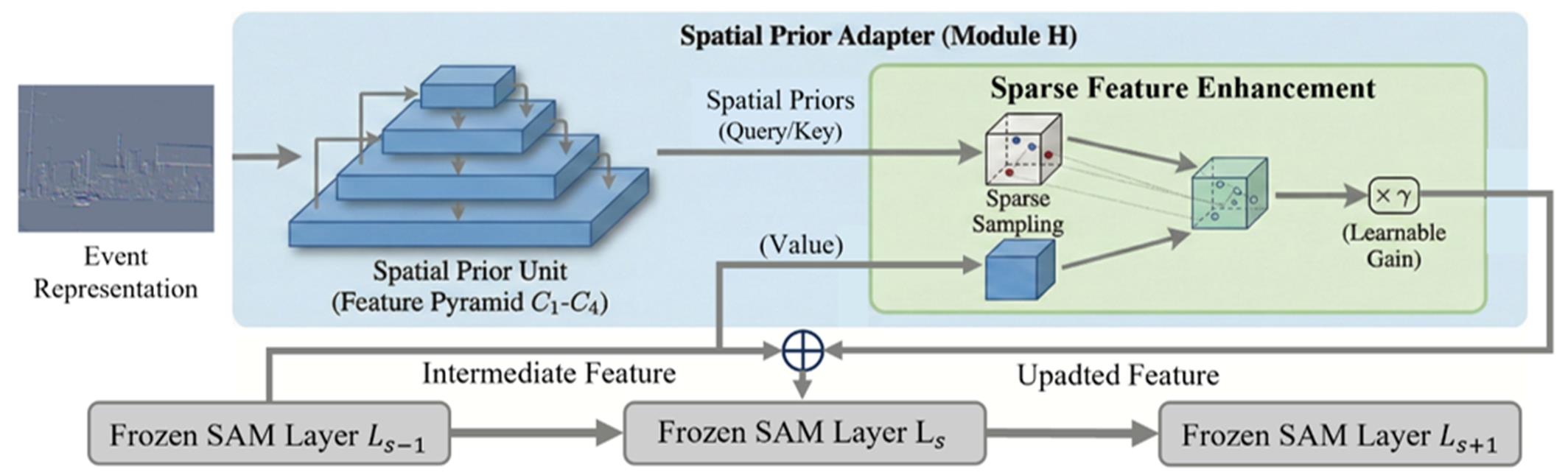}
\caption{Spatial Prior Adaptation Module $H$. Multi-scale priors extracted from the event representation interact with SAM tokens through residual attention-based modulation.}
\label{fig:spatial_prior}
\end{figure}

As shown in Figure~\ref{fig:spatial_prior}, $H$ extracts multi-scale spatial priors $F_{\mathrm{sp}}^l$ from $R_E$ and injects them into selected encoder layers via cross-attention-based residual modulation:

\begin{equation}
\widetilde{\Phi}_E^l
=
\Phi_E^l
+
\mathrm{Proj}
\left(
\mathrm{Attn}
(
Q=\Phi_E^l,
K=F_{\mathrm{sp}}^l,
V=F_{\mathrm{sp}}^l
)
\right),
\label{eq:spa}
\end{equation}

where $\Phi_E^l$ denotes the event tokens at the $l$-th encoder layer, $F_{\mathrm{sp}}^l$ represents the spatial priors projected to the same token dimension, and $\widetilde{\Phi}_E^l$ is the adapted event feature. This design enables SAM tokens to query event-induced structural cues while preserving the image-domain mask prior learned by SAM. Compared with full fine-tuning, $H$ is more parameter-efficient and less prone to overfitting under EMAF training, as it adapts intermediate tokens without modifying the SAM weights. Rather than serving as the primary bridge from raw events to SAM, $H$ complements the structure-centric representation by reducing the residual feature mismatch between sparse event structures and dense image-pretrained tokens.

\textbf{Sparse Token Alignment.}
After obtaining image and event tokens from the frozen encoder, directly minimizing their feature discrepancy is biased. Image tokens densely cover appearance, texture, and background regions, whereas event responses are sparsely activated around motion-induced structures. Direct global alignment therefore forces the event branch to mimic RGB information that is weakly observable or absent in event streams.

To address this token-density mismatch, we introduce a Sparse Token Alignment Module $A$. Instead of changing the token number, $A$ uses event-branch attention maps to project dense RGB teacher tokens onto event-visible structural supports before distillation. Let $\Phi_I,\Phi_E \in \mathbb{R}^{N \times C}$ denote image and event tokens on the same token grid. Given the event attention maps $\{\mathcal{A}_E^l\}_{l\in\mathcal{S}}$ from spatial-prior-injected layers, we first aggregate them across selected layers and heads:
\begin{equation}
S_E
=
\operatorname{Avg}_{l\in\mathcal{S},h}
\left(
\mathcal{A}_{E}^{l,h}
\right),
\quad
S_E \in \mathbb{R}^{N \times N}.
\label{eq:attention_aggregation}
\end{equation}
Then, for each event token, only the top-$k$ structurally correlated teacher tokens are retained and row-normalized:
\begin{equation}
M_E
=
\operatorname{TopKSoftmax}(S_E),
\quad
M_E \in \mathbb{R}^{N \times N}.
\label{eq:sparse_matrix}
\end{equation}
The dense teacher tokens are projected into the event-guided sparse support by
\begin{equation}
\widetilde{\Phi}_I
=
M_E \Phi_I,
\quad
\widetilde{\Phi}_I \in \mathbb{R}^{N \times C}.
\label{eq:sparse_teacher}
\end{equation}
The feature alignment loss is defined as
\begin{equation}
\mathcal{L}_{\mathrm{align}}
=
\frac{1}{N}
\left\|
\widetilde{\Phi}_I-\Phi_E
\right\|_2^2.
\label{eq:align_loss}
\end{equation}
Through top-$k$ dense-to-sparse projection, the event branch learns from RGB teacher responses that are structurally visible in the event stream, rather than from dense textures and background patterns. This improves cross-modal feature compatibility while preserving SAM's contour-aware priors.

\textbf{Inference.}
After training, the RGB branch, teacher extraction, and Sparse Token Alignment Module $A$ are discarded. Only the event representation module $P$, spatial prior adaptation module $H$, frozen SAM encoder, and frozen SAM mask decoder are retained. Given an event stream, $P$ first generates the structure-centric representation $R_E$, which is encoded by the frozen SAM encoder augmented with $H$. The resulting event tokens are fed into the SAM mask decoder following the automatic mask generation protocol with fixed grid prompts. Therefore, the model performs event-only instance segmentation without requiring RGB images, manual prompts, or event mask annotations at test time.

\section{Experiments}

\begin{table*}[t]
\centering

\begin{flushleft}
    \fontsize{9pt}{10.8pt}\selectfont
    $^{\dagger}$ Lacking public training code, we cite its retrained result reported in~\cite{Chen_2024_CVPR} under the same experimental configuration.
\end{flushleft}

\renewcommand{\arraystretch}{1.2}
\setlength{\tabcolsep}{0.8mm}
\fontsize{9pt}{10.8pt}\selectfont

\begin{tabular}{c cccc cccc cccc cccc}
\toprule
\multirow{2}{*}{\textbf{Method}}
& \multicolumn{4}{c}{\textbf{Hard}}
& \multicolumn{4}{c}{\textbf{Medium}}
& \multicolumn{4}{c}{\textbf{Easy}}
& \multicolumn{4}{c}{\textbf{All}} \\
\cmidrule(lr){2-5}
\cmidrule(lr){6-9}
\cmidrule(lr){10-13}
\cmidrule(lr){14-17}
& mP & mR & mIoU & aIoU
& mP & mR & mIoU & aIoU
& mP & mR & mIoU & aIoU
& mP & mR & mIoU & aIoU \\
\midrule

SAM~\cite{kirillov2023segment}
& 0.26 & 0.74 & 0.15 & 0.29
& 0.38 & 0.71 & 0.25 & 0.41
& 0.52 & 0.75 & 0.39 & 0.58
& 0.39 & \underline{0.73} & 0.26 & 0.43 \\
\midrule

E2VID~\cite{rebecq2019high}
& 0.46 & 0.64 & 0.26 & 0.36
& 0.55 & 0.58 & 0.32 & 0.44
& 0.62 & 0.60 & 0.38 & 0.54
& 0.54 & 0.61 & 0.32 & 0.45 \\

ETNet~\cite{weng2021event}
& \textbf{0.60} & 0.52 & 0.31 & 0.35
& \textbf{0.64} & 0.52 & 0.35 & 0.42
& \underline{0.68} & 0.56 & 0.40 & 0.51
& \textbf{0.63} & 0.53 & 0.35 & 0.42 \\
\midrule

$^{\dagger}$EVD~\cite{wang2021evdistill}
& \underline{0.53} & 0.51 & 0.23 & 0.30
& \underline{0.64} & 0.46 & 0.27 & 0.34
& \textbf{0.72} & 0.46 & 0.32 & 0.40
& \underline{0.63} & 0.47 & 0.27 & 0.34 \\

ESS~\cite{sun2022ess}
& 0.29 & \textbf{0.77} & 0.18 & 0.32
& 0.41 & \underline{0.73} & 0.27 & 0.45
& 0.55 & \underline{0.73} & 0.40 & 0.57
& 0.42 & \underline{0.74} & 0.28 & 0.45 \\

$^{\dagger}$DTL~\cite{wang2021dual}
& 0.32 & 0.75 & 0.20 & 0.35
& 0.45 & 0.70 & 0.28 & 0.46
& 0.57 & 0.71 & 0.40 & 0.59
& 0.44 & 0.71 & 0.29 & 0.46 \\
\midrule

NGA~\cite{hu2020learning}
& 0.34 & 0.73 & 0.21 & 0.35
& 0.44 & 0.70 & 0.29 & 0.45
& 0.56 & 0.72 & 0.40 & 0.58
& 0.45 & 0.71 & 0.30 & 0.45 \\

$^{\dagger}$LFI~\cite{deng2021learning}
& 0.31 & \underline{0.76} & 0.18 & 0.33
& 0.42 & 0.71 & 0.26 & 0.44
& 0.56 & 0.71 & 0.38 & 0.56
& 0.42 & 0.72 & 0.27 & 0.44 \\

ESAM~\cite{Chen_2024_CVPR}
& 0.50 & 0.72 & 0.34 & \underline{0.47}
& 0.61 & 0.69 & 0.40 & 0.54
& 0.66 & \underline{0.73} & \underline{0.49} & \textbf{0.65}
& 0.59 & 0.71 & \underline{0.41} & \underline{0.55} \\
\midrule

ExACT~\cite{zhou2024exact}+\textbf{FT}
& 0.38 & 0.65 & 0.30 & 0.48
& 0.48 & 0.68 & 0.34 & 0.51
& 0.55 & 0.70 & 0.39 & 0.54
& 0.47 & 0.67 & 0.33 & 0.52 \\

EvRepSL~\cite{qu2024evrepsl}+\textbf{FT}
& 0.45 & 0.54 & 0.35 & \underline{0.47}
& 0.53 & 0.62 & \underline{0.41} & \underline{0.55}
& 0.59 & 0.68 & 0.48 & \underline{0.64}
& 0.52 & 0.61 & \underline{0.41} & \underline{0.55} \\

OmniE~\cite{yan2026omnievent}+\textbf{FT}
& 0.36 & 0.58 & 0.27 & 0.44
& 0.41 & 0.62 & 0.28 & 0.50
& 0.56 & 0.71 & 0.38 & 0.55
& 0.44 & 0.59 & 0.31 & 0.54 \\

\textbf{Ours}
& 0.49 & 0.72 & \textbf{0.42} & \textbf{0.52}
& 0.50 & \textbf{0.74} & \textbf{0.45} & \textbf{0.59}
& 0.50 & \textbf{0.75} & \textbf{0.49} & \underline{0.64}
& 0.48 & \textbf{0.74} & \textbf{0.45} & \textbf{0.59} \\
\bottomrule
\end{tabular}

\caption{Quantitative comparison on the RGBE dataset. Methods are categorized from top to bottom into five types: image-based, reconstruction-based, methods with the E2VID backbone, domain adaptation, and representation-oriented. All metrics are positively correlated with performance, the best and second-best results are highlighted in \textbf{bold} and \underline{underlined}. \textbf{FT} denotes existing representation schemes fine-tuned under our proposed architecture.}
\label{tab:tab1}
\end{table*}

\textbf{Datasets and Metrics.}
We evaluate our method on RGBE~\cite{Chen_2024_CVPR}, MVSEC~\cite{zhu2018multivehicle}, DSEC~\cite{gehrig2021dsec}, and DDD17~\cite{binas2017ddd17}. RGBE ($260 \times 346$) contains 65,957 synchronized event--RGB pairs, where 64,957 clear pairs are used for training and the remaining 1,000 clear pairs for testing. Following the standard protocol in~\cite{Chen_2024_CVPR}, we use the benchmark-provided reference masks for clear-condition evaluation. These masks are used only for evaluation and are never involved in training or distillation. Since RGBE also provides degraded samples without reliable reference masks, we manually annotate 200 degraded samples from event-voxel visualizations for auxiliary robustness evaluation. MVSEC, DDD17 (both $260 \times 346$), and DSEC ($480 \times 640$) are used only for cross-dataset generalization, with DSEC and DDD17 results provided in the supplementary material. We report mP, mR, mIoU, following prior works~\cite{Chen_2024_CVPR}, we treat mIoU as the primary metric due to the matching instability of mP and mR.

\textbf{Experimental Setup.}
We use the SAM-pretrained ViT-B encoder as the frozen backbone. Experiments are conducted on four NVIDIA GeForce RTX 4090D GPUs. For fair comparison, all competing representations and transfer paradigms are paired with the same frozen SAM mask decoder, while their event-side encoders and adaptation modules are retrained on the RGBE training split under an identical event instance segmentation protocol. This protocol uses the same data, RGB-to-event distillation setting, post-processing strategy, and evaluation metrics. Therefore, performance differences mainly reflect the effectiveness of event representation and cross-modal adaptation rather than decoder design.

\subsection{Qualitative and Quantitative Comparisons}

\begin{figure}[]
\centering
\includegraphics[width=\columnwidth]{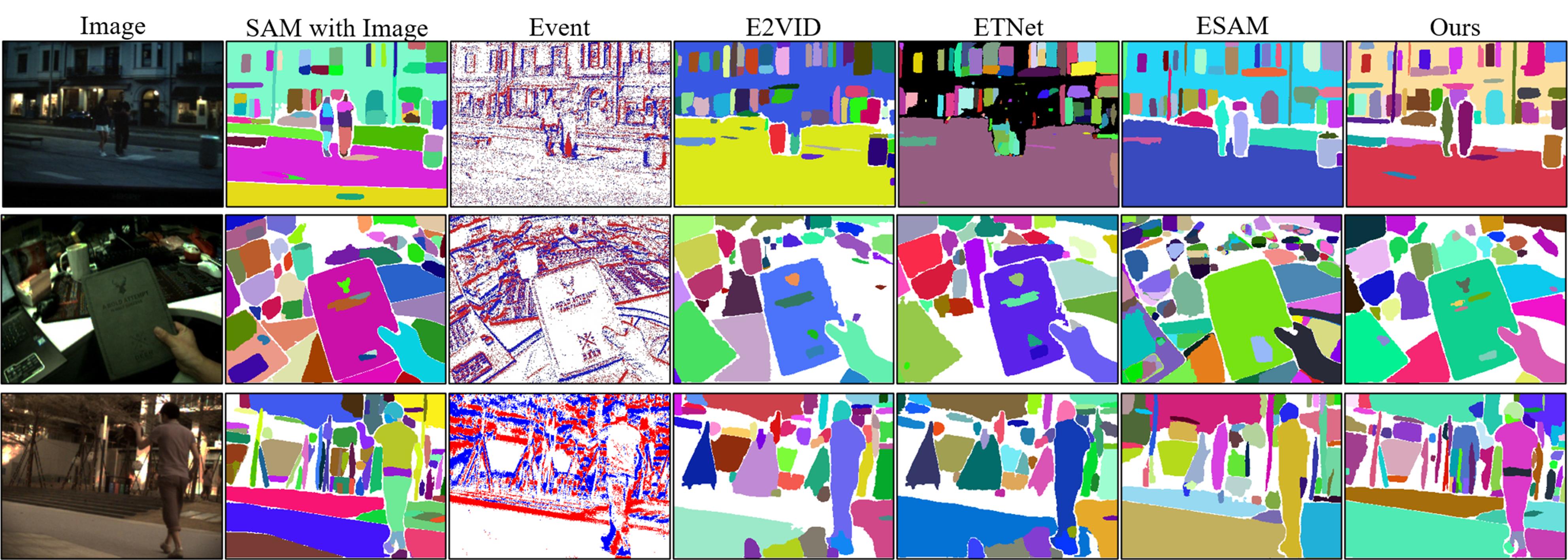}
\caption{Qualitative comparison on the RGBE dataset.}
\label{fig:exp1}
\end{figure}

\textbf{Results on RGBE.} As shown in Table~\ref{tab:tab1}, the proposed method achieves the best overall mIoU and aIoU among all completed comparisons. Although several baselines perform competitively in Easy scenes, most degrade substantially as scene complexity increases, whereas our method better preserves object contours in Medium and Hard scenes, improving the overall mIoU from 0.41 to 0.45 over the strongest baseline, corresponding to a relative gain of over 9\%. Reconstruction-based methods often produce imbalanced predictions: ETNet and EVD achieve high mP with conservative masks but suffer from low recall, while ESS and DTL retain higher recall at the cost of lower mIoU. ESAM performs well in simple scenes but degrades under complex event distributions, and representation baselines show that stronger event encoding alone does not ensure SAM-compatible transfer, as ExACT+FT underperforms voxel-based ESAM and EvRepSL+FT remains limited in overall mIoU and aIoU. These results indicate that general-purpose event representations are not well aligned with SAM's structural priors. By jointly learning a structure-centric representation and residual event-aware adaptation, our method achieves a better balance among recall, contour accuracy, and mask quality. Figure~\ref{fig:exp1} further shows that it produces more accurate masks and clearer contours in complex scenes.

\begin{table}[t]
\centering

\small
\renewcommand{\arraystretch}{0.95}
\setlength{\tabcolsep}{1.2mm}
\begin{tabular}{c cccc cccc}
    \toprule
    \multirow{2}{*}{\textbf{Method}} 
    & \multicolumn{4}{c}{\textbf{MVSEC Indoor}} 
    & \multicolumn{4}{c}{\textbf{MVSEC Outdoor}} \\
    \cmidrule(lr){2-5} \cmidrule(lr){6-9}
    & mP & mR & mIoU & aIoU 
    & mP & mR & mIoU & aIoU \\
    \midrule
    SAM 
    & 0.38 & 0.66 & 0.24 & 0.41 
    & 0.41 & 0.71 & 0.28 & 0.51 \\
    \midrule
    E2VID 
    & 0.48 & 0.68 & 0.32 & 0.46 
    & 0.64 & 0.59 & 0.38 & 0.52 \\
    ETNet 
    & \underline{0.54} & 0.60 & 0.36 & 0.43 
    & \textbf{0.71} & 0.52 & 0.38 & 0.46 \\
    \midrule
    $^{\dagger}$EVD 
    & \textbf{0.61} & 0.47 & 0.29 & 0.34 
    & 0.64 & 0.47 & 0.29 & 0.38 \\
    ESS 
    & 0.42 & \textbf{0.76} & 0.31 & \underline{0.49} 
    & 0.46 & 0.72 & 0.32 & 0.53 \\
    $^{\dagger}$DTL 
    & 0.44 & \underline{0.74} & 0.32 & \underline{0.49} 
    & 0.52 & 0.68 & 0.34 & \underline{0.55} \\
    \midrule
    NGA 
    & 0.46 & 0.72 & 0.32 & \underline{0.49} 
    & 0.41 & \underline{0.73} & 0.31 & 0.50 \\
    $^{\dagger}$LFI 
    & 0.44 & \underline{0.74} & 0.31 & \underline{0.49} 
    & 0.48 & 0.70 & 0.32 & 0.54 \\
    ESAM
    & 0.53 & 0.70 & \underline{0.38} & \underline{0.49} 
    & \underline{0.64} & 0.67 & \underline{0.42} & \underline{0.55} \\
    \midrule
    \textbf{Ours} 
    & 0.46 & 0.70 & \textbf{0.43} & \textbf{0.59} 
    & 0.53 & \textbf{0.73} & \textbf{0.48} & \textbf{0.60} \\
    \bottomrule
\end{tabular}

\caption{Quantitative comparison on the MVSEC dataset.}
\label{tab:tab2}
\end{table}

\textbf{Results on MVSEC.}
As reported in Table~\ref{tab:tab2}, the evaluation on MVSEC verifies the cross-dataset generalization ability of our method. Although MVSEC is not used during training, our approach achieves the best mIoU and aIoU in both Indoor and Outdoor scenes. Specifically, compared with the strongest baseline ESAM, our method improves mIoU from 0.38 to 0.43 and aIoU from 0.49 to 0.59 in Indoor scenes, and improves mIoU from 0.42 to 0.48 and aIoU from 0.55 to 0.60 in Outdoor scenes. These gains indicate that the proposed structure-centric representation preserves transferable contour cues beyond the training domain, demonstrating stronger generalization for event instance segmentation.

\subsection{Ablation Studies}

\begin{figure}[t]
    \centering
    \includegraphics[width=\columnwidth]{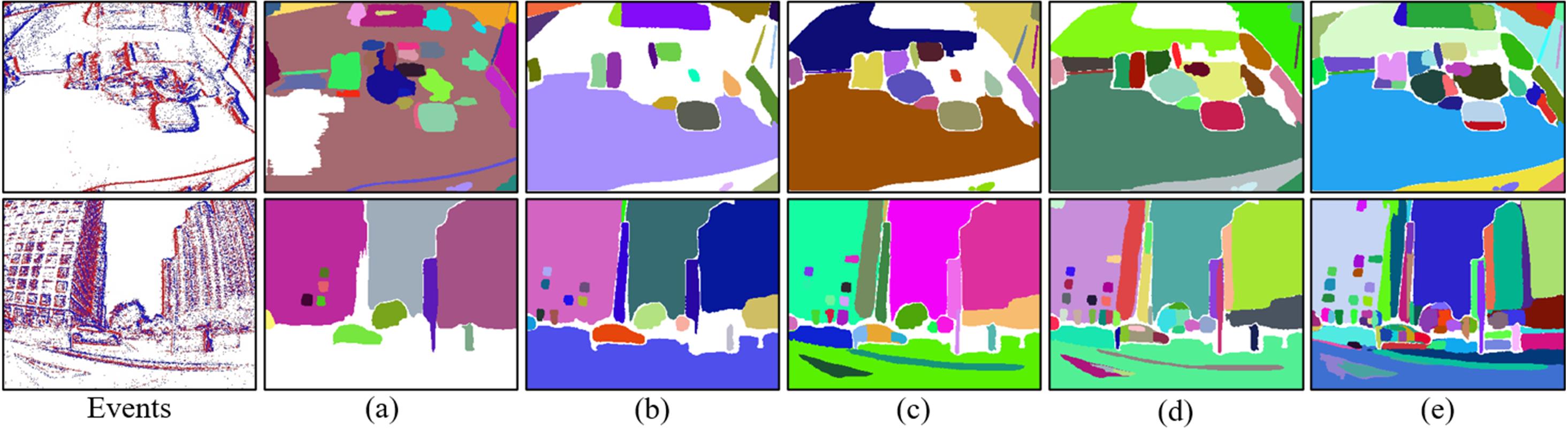}
    \caption{Qualitative results of the ablation study. The first column shows the input event data, and the subsequent columns show the segmentation results of configurations (a)--(e) in Table~\ref{tab:tab3}.}
    \label{fig:exp3}
\end{figure}

In this section, we investigate the effectiveness of the proposed modules. Configurations (a)--(e) in Table~\ref{tab:tab3} are obtained by disabling different components, and Figure~\ref{fig:exp3} shows the corresponding qualitative results.

Comparing configurations (a)--(c), introducing the representation module $P$ improves mIoU from $0.26$ to $0.30$, indicating that structure-centric event modeling provides useful contour cues for instance-level mask prediction. Using the spatial prior adaptation module $H$ alone further improves mIoU and aIoU to $0.34$ and $0.47$, respectively, showing that event-aware spatial priors help refine structural responses in the frozen SAM encoder. Although $P$ alone slightly decreases aIoU, it improves fine-grained localization and can be complemented by feature adaptation.

Comparing configurations (b) and (d), adding the sparse token alignment module $A$ improves mIoU from $0.30$ to $0.38$ and aIoU from $0.41$ to $0.50$, validating the importance of bridging the token-density gap between dense RGB teacher features and sparse event responses. The full model in configuration (e) achieves the best mIoU of $0.45$ and aIoU of $0.59$, demonstrating that $P$, $H$, and $A$ are complementary for region consistency and structural accuracy.

\begin{figure}[]
  \centering
  \includegraphics[width=\columnwidth]{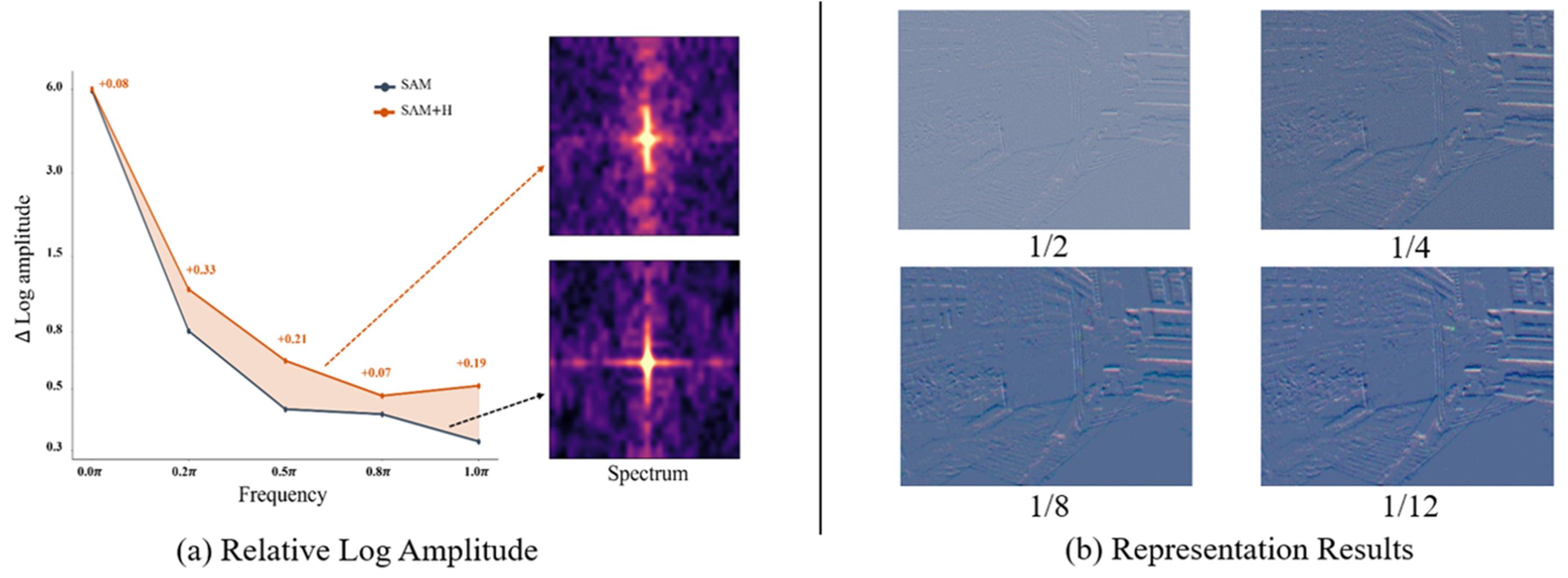}
  \caption{Frequency-domain analysis and visualization. (a) Relative log-amplitude differences and spectra of outputs with and without the $H$ module. (b) Representations learned with different spectral filtering radii.}
  \label{fig:freq}
\end{figure}

To further analyze the effect of the spatial prior adaptation module $H$, Figure~\ref{fig:freq} (a) compares the relative log-amplitude of output features \cite{chen2022vision} in the Fourier domain with and without $H$. In the frequency range above $0.2\pi$, features with $H$ show stronger responses, indicating that the injected spatial priors help enhance high-frequency structural details for segmentation.

\begin{table}[t]
    \centering
    \small
    \renewcommand{\arraystretch}{1.05}
    \begin{tabular}{cccccc}
        \toprule
        No. & $P$ & $H$ & $A$ & mIoU & aIoU \\
        \midrule
        a & $\times$     & $\times$     & $\times$     & 0.26 & 0.43 \\
        b & $\checkmark$ & $\times$     & $\times$     & 0.30 & 0.41 \\
        c & $\times$     & $\checkmark$ & $\times$     & 0.34 & 0.47 \\
        d & $\checkmark$ & $\times$     & $\checkmark$ & 0.38 & 0.50 \\
        e & $\checkmark$ & $\checkmark$ & $\checkmark$ & \textbf{0.45} & \textbf{0.59} \\
        \bottomrule
    \end{tabular}

    \caption{Ablation study of the proposed modules on RGBE.}
    \label{tab:tab3}
\end{table}

In the representation module, we use FFT-based high-pass filtering to extract RGB structural cues for supervising event representations. To study the influence of the spectral filtering radius $r$, we report the quantitative results in Table~\ref{tab:radius}.

\begin{table}[t]
    \centering

    \footnotesize
    \renewcommand{\arraystretch}{1.1}
    \begin{tabular*}{\columnwidth}{@{\extracolsep{\fill}}cccccc}
        \toprule
        \shortstack[c]{Filtering radius} & 0 & 1/12 & 1/8 & 1/4 & 1/2 \\
        \midrule
        mIoU & 0.41 & 0.44 & \textbf{0.45} & 0.41 & 0.30 \\
        aIoU & 0.57 & 0.58 & \textbf{0.59} & 0.52 & 0.49 \\
        \bottomrule
    \end{tabular*}
        \caption{Ablation study on the frequency filtering radius.}
    \label{tab:radius}
\end{table}

The results show that $r=1/8$ achieves the best mIoU and aIoU. A smaller radius retains redundant low-frequency information, which weakens boundary emphasis, while an overly large radius removes useful structural cues and degrades segmentation performance. The inferior result of $r=0$ further confirms that moderate high-frequency supervision is beneficial for learning SAM-compatible event representations. Figure~\ref{fig:freq} (b) provides the corresponding representation visualizations.

Despite extensive studies on event representations, representations tailored for cross-modal foundation-model transfer remain underexplored. To evaluate our representation module, we replace only the representation component and retrain each variant under the same framework.

As shown in Table~\ref{tab:tab5}, our representation achieves the best mIoU and aIoU with only $15.7$K parameters. Compared with the voxel baseline, both E2VID and our method improve mIoU, suggesting the benefit of transfer-oriented structural representations for SAM-based event segmentation. Compared with E2VID, our module obtains higher accuracy with far fewer parameters and comparable latency, showing a better accuracy-efficiency trade-off. In contrast, ExACT and OmniE performs worse than the voxel baseline, indicating that general-purpose event representations may not be directly compatible with structure-oriented SAM transfer.

\begin{table}[t]
\centering

\small
\renewcommand{\arraystretch}{1.05}
\setlength{\tabcolsep}{0.8mm}
\begin{tabular}{ccccc}
\toprule
Method & mIoU & aIoU & Params & Time \\
\midrule
Voxel~\cite{zhu2019unsupervised}+\textbf{FT}
& 0.42 & 0.58 & -- & \textbf{89.5 ms} \\
TS~\cite{lagorce2016hots}+\textbf{FT}
& 0.41 & 0.56 & -- & \underline{92.1 ms} \\
ExACT~\cite{zhou2024exact}+\textbf{FT}
& 0.35 & 0.50 & -- & 92.2 ms \\
\midrule
EvRepSL~\cite{qu2024evrepsl}+\textbf{FT}
& 0.41 & 0.56 & 6.6M & 233.7 ms \\
E2VID~\cite{rebecq2019high}+\textbf{FT}
& \underline{0.44} & \underline{0.58} & 10.7M & 95.4 ms \\
OmniE~\cite{yan2026omnievent}+\textbf{FT}
& 0.34 & 0.54 & 121.3M & 133.9 ms \\
\textbf{Ours}
& \textbf{0.46} & \textbf{0.60} & \textbf{15.7K} & 94.9 ms \\
\bottomrule
\end{tabular}

\caption{Event representation comparison under the same framework on MVSEC. Voxel, TS, and ExACT are non-learning methods, while others are learning-based. Params/Time: representation parameters/total segmentation latency. \textbf{FT}: fine-tuned with our $H$ and $A$ modules.}
\label{tab:tab5}
\end{table}

\begin{table}[b]
    \centering
    \small
    \renewcommand{\arraystretch}{1.1}
    \setlength{\tabcolsep}{1mm}
    \begin{tabular}{ccccccc}
        \toprule
        \textbf{Metric}
        & \textbf{E2VID}
        & \textbf{ETNet}
        & \textbf{ESAM}
        & \textbf{E2VID+FT}
        & \textbf{TS+FT}
        & \textbf{Ours} \\
        \midrule
        mIoU
        & 0.35
        & 0.37
        & 0.37
        & 0.40
        & 0.38
        & \textbf{0.42} \\
        aIoU
        & 0.50
        & 0.48
        & 0.51
        & 0.52
        & 0.51
        & \textbf{0.55} \\
        \bottomrule
    \end{tabular}
    \caption{Results on 200 hand-annotated degraded samples.}
    \label{tab:tab4}
\end{table}

\begin{figure}[tb]
    \centering
    \includegraphics[width=0.98\columnwidth]{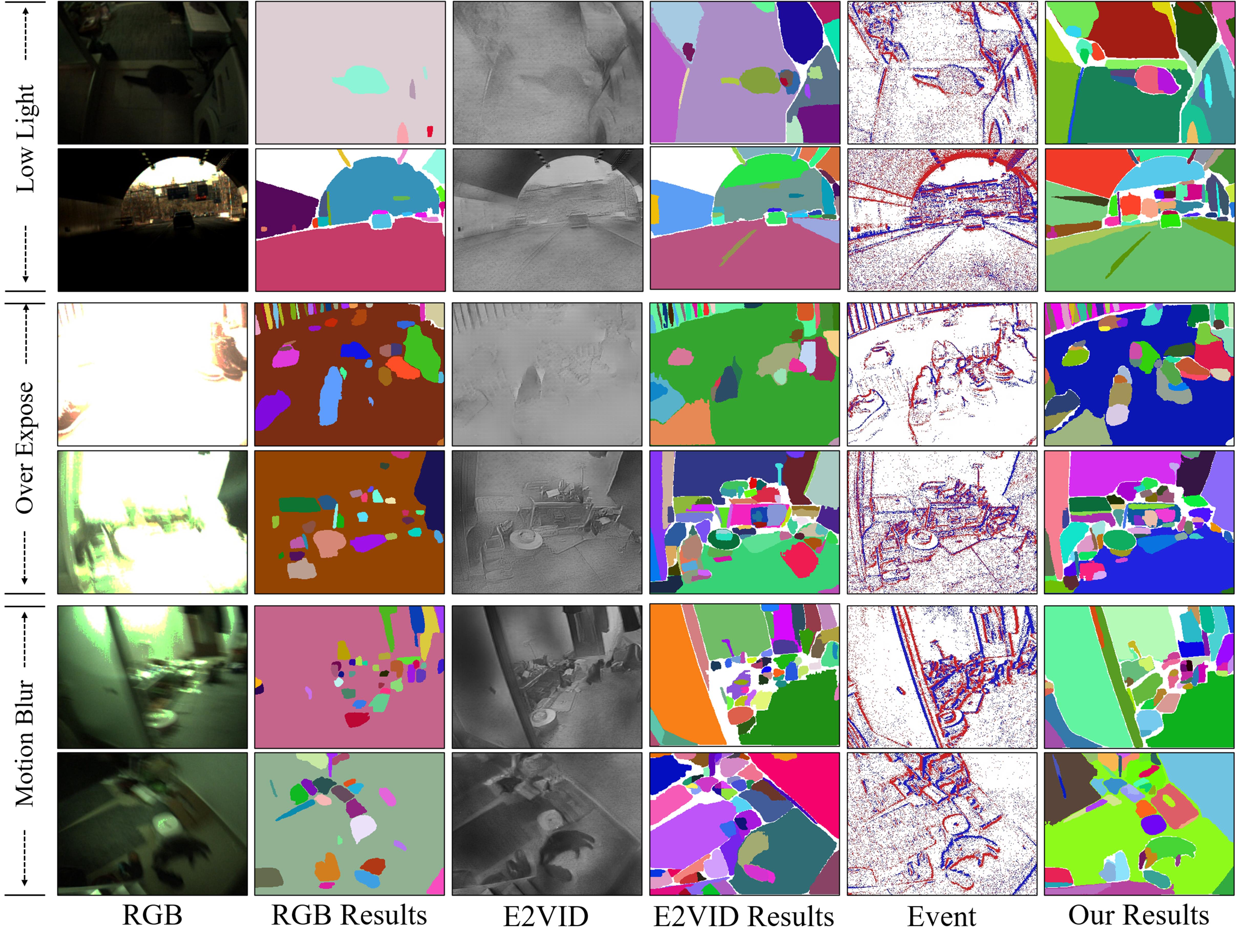}
    \caption{Visualization in degraded environments.}
    \label{fig:exp4}
\end{figure}

Furthermore, event streams can retain useful structural cues in complex and degraded environments. To evaluate robustness, we construct a manually annotated set of 200 degraded RGBE samples, where instance masks are annotated from event-voxel visualizations. As shown in Table~\ref{tab:tab4}, our method achieves the best performance among the compared methods, with an mIoU of 0.42 and an aIoU of 0.55. Figure~\ref{fig:exp4} further shows that reconstructed pseudo-frames are less stable in degraded scenarios, leading to fluctuating segmentation quality across different cases. In contrast, our method consistently maintains favorable segmentation performance by preserving reliable structural cues from event streams.

\begin{table}[tb]
    \centering

    \small
    \renewcommand{\arraystretch}{0.85}
    \setlength{\tabcolsep}{1.5mm}
    \begin{tabular}{llll}
        \toprule
        Representation & Adaptation Strategy & mIoU & aIoU \\
        \midrule
        Voxel
        & ESAM~\cite{Chen_2024_CVPR}
        & \underline{0.40}
        & \underline{0.53} \\
        Voxel
        & ViTAdapter~\cite{chen2022vision}
        & 0.36
        & \underline{0.53} \\
        Voxel
        & LoRA~\cite{hu2022lora}
        & 0.27
        & 0.45 \\
        Voxel
        & \textbf{Ours} (H+A)
        & \textbf{0.42}
        & \textbf{0.58} \\
        \midrule
        Struct Rep.
        & ESAM~\cite{Chen_2024_CVPR}
        & \underline{0.45}
        & 0.56 \\
        Struct Rep.
        & ViTAdapter~\cite{chen2022vision}
        & 0.42
        & \underline{0.57} \\
        Struct Rep.
        & LoRA~\cite{hu2022lora}
        & 0.29
        & 0.46 \\
        Struct Rep.
        & \textbf{Ours} (H+A)
        & \textbf{0.46}
        & \textbf{0.60} \\
        \bottomrule
    \end{tabular}
    \caption{Event representation comparison under different adaptation strategies on MVSEC. \textbf{Voxel} is the default representation for ESAM; \textbf{Struct Rep.} is our proposed one.}
    \label{tab:rep_adapt}
\end{table}

Finally, Table~\ref{tab:rep_adapt} further disentangles the effects of event representation and adaptation strategy. Beyond ESAM, we also compare ViTAdapter and LoRA ($r=16,\alpha=32$). Under each adaptation strategy, replacing the voxel representation with our structural representation consistently improves performance, increasing mIoU/aIoU from 0.40/0.53 to 0.45/0.56 with ESAM, from 0.36/0.53 to 0.42/0.57 with ViTAdapter, and from 0.42/0.58 to 0.46/0.60 with H+A. Conversely, under a fixed representation, our H+A achieves the best results for voxel and structural inputs, outperforming ESAM, ViTAdapter, and LoRA. These results indicate that the proposed representation provides a more compatible input interface for SAM-based transfer, while residual spatial adaptation and sparse token alignment improve feature alignment and global mask consistency. Overall, the representation and adaptation components are complementary and form a more effective event-to-SAM transfer pipeline.

\section{Conclusion}

In this paper, we addressed Event-Mask-Annotation-Free instance segmentation from the perspective of representation compatibility. Instead of reconstructing dense pseudo-images or directly adapting event voxels to SAM, we propose to learn a structure-centric event representation that preserves event-induced contours and provides a more suitable input interface for image-pretrained foundation models. Based on this representation, spatial prior adaptation further reduces the residual feature gap between sparse event structures and frozen SAM tokens, while sparse token alignment enables more reliable RGB-to-event distillation by focusing on event-visible structural supports. 

\clearpage
\setcounter{page}{1}

\newcommand{\maketitlesupplementary}[1]{%
  \twocolumn[{%
    \centering
    {\fontsize{16pt}{20pt}\selectfont\bfseries #1\par}
    \vspace{0.6em}
    {\fontsize{14pt}{18pt}\selectfont Supplementary Material\par}
    \vspace{1em}
  }]%
}

\maketitlesupplementary{Structure-Centric Event Representation for Event-Mask-Annotation-Free Instance Segmentation}

\section{Implementation Details of P/H/A Modules}
\label{sec:supp_pha}

This section reports the implementation details of the Event Representation Module $P$, Spatial Prior Adaptation Module $H$, and Sparse Token Alignment Module $A$. The SAM encoder is frozen during training, and only the event-side modules are optimized.

\begin{table}[h]
\centering
\small
\begin{tabular}{ll}
\hline
\textbf{Config} & \textbf{Value} \\
\hline
input event tensor & $B \times T \times 1 \times H \times W$ \\
temporal length & $T=3$ \\
event accumulation & signed polarity map \\
stacked SAM input & $B \times 3 \times H \times W$ \\
DWConv channels & $[1,16,32]$ \\
DWConv kernel size & 3 \\
DWConv padding & 1 \\
normalization & BatchNorm, LayerNorm \\
activation & ReLU \\
temporal modeling & lightweight recurrent aggregation \\
GRU input dim & 32 \\
GRU hidden dim & 64 \\
residual projection & $1 \times 1$ Conv$(32,64)$ \\
modulation head & $1 \times 1$ Conv$(64,6)$ \\
output representation & $B \times 3 \times H \times W$ \\
learnable parameters &15.7K\\
\hline
\end{tabular}
\caption{Configuration of the Module $P$.}
\label{tab:supp_p_config}
\end{table}

\paragraph{Event Representation Module $P$.}
Given an event stream synchronized with an RGB frame, we divide events into $T=3$ temporal bins and accumulate positive and negative events into signed polarity maps:
\begin{equation}
    V_E \in \mathbb{R}^{B \times T \times 1 \times H \times W}.
\end{equation}
The three temporal maps are stacked as the SAM-compatible input:
\begin{equation}
    X_E \in \mathbb{R}^{B \times 3 \times H \times W}.
\end{equation}
$P$ predicts spatially varying scale and bias maps through lightweight convolutional encoding and recurrent temporal aggregation:
\begin{equation}
    \mathbf{S}=0.5+\sigma(\mathbf{S}_0), \quad
    \boldsymbol{\beta}=0.5\cdot\tanh(\boldsymbol{\beta}_0),
    \quad
    \mathbf{S},\boldsymbol{\beta}\in\mathbb{R}^{B \times 3 \times H \times W}.
\end{equation}
The final event representation is obtained by pixel-wise affine modulation:
\begin{equation}
    R_E=\mathbf{S}\odot X_E+\boldsymbol{\beta}.
\end{equation}
This design allows $P$ to adapt event responses at different spatial locations while preserving sparse structural patterns.

\begin{table}[h]
\centering
\small
\begin{tabular}{ll}
\hline
\textbf{Config} & \textbf{Value} \\
\hline
input shape & $B \times 3 \times H \times W$ \\
base channels & 64 \\
embedding dim & 768 \\
stem channels & $[3,64,64,64]$ \\
stem conv kernel & 3 \\
stem strides & $[2,1,1]$ \\
stem pooling & MaxPool$(k=3,s=2,p=1)$ \\
prior stages & $\{1/8,1/16,1/32\}$ \\
stage channels & $[128,256,256]$ \\
projection & $1 \times 1$ Conv to 768 \\
level embeddings & 3 levels, dim 768 \\
injected ViT blocks & $[2,5,8,11]$ \\
injector type & MultiScaleDeformableAttention \\
injector query & event-side SAM tokens \\
injector key/value & multi-scale event priors \\
injector heads & 12 \\
injector levels & 3 \\
sampling points & 4 \\
reference points & normalized token-grid coordinates \\
SAM encoder & frozen \\
learnable parameters & 3.1M\\
\hline
\end{tabular}
\caption{Configuration of the Module $H$.}
\label{tab:supp_h_config}
\end{table}

\paragraph{Spatial Prior Adaptation Module $H$.}
The module $H$ injects multi-scale event-aware priors into selected frozen SAM blocks. Given $R_E$, a lightweight convolutional stem extracts prior features at $\{1/8,1/16,1/32\}$ resolutions and projects them to the SAM embedding dimension $C=768$.

For the $l$-th selected block, let $\Phi_E^l \in \mathbb{R}^{B \times N \times C}$ denote the event-side SAM tokens. We use $\Phi_E^l$ as query and the multi-scale event priors as key/value features:
\begin{equation}
    \Delta \Phi_E^l =
    \mathrm{MSDeformAttn}
    \left(
    Q=\mathrm{LN}(\Phi_E^l),
    \mathcal{F}_{\mathrm{sp}},
    \mathcal{R}
    \right),
\end{equation}
where 
\begin{equation}
    \mathcal{F}_{\mathrm{sp}}
    =
    \{F_{\mathrm{sp}}^{1/8},F_{\mathrm{sp}}^{1/16},F_{\mathrm{sp}}^{1/32}\},
\end{equation}
and $\mathcal{R}$ denotes normalized reference points on the token grid. The adapted tokens are computed by
\begin{equation}
    \widetilde{\Phi}_E^l =
    \Phi_E^l + \gamma_l \cdot \mathrm{Proj}(\Delta \Phi_E^l),
\end{equation}
where $\gamma_l$ is initialized to 0.

\begin{table}[t]
\centering
\small
\begin{tabular}{ll}
\hline
\textbf{Config} & \textbf{Value} \\
\hline
teacher tokens & $\Phi_I \in \mathbb{R}^{B \times N \times C}$ \\
event tokens & $\Phi_E \in \mathbb{R}^{B \times N \times C}$ \\
token grid & $32 \times 32$ after resizing to $512 \times 512$ \\
token number $N$ & 1024 \\
channel dim $C$ & 768 \\
attention source & event-side SAM self-attention maps \\
selected attention layers & $[2,5,8,11]$ \\
attention heads & 12 \\
attention aggregation & average over layers and heads \\
structural matrix & $S_E \in \mathbb{R}^{B \times N \times N}$ \\
sparse selection & Top-$k$ per row \\
default $k$ & 64 \\
normalization & row-wise softmax \\
alignment matrix & $M_E \in \mathbb{R}^{B \times N \times N}$ \\
teacher projection & $\widetilde{\Phi}_I = M_E \Phi_I$ \\
alignment loss & $\frac{1}{N}\|\widetilde{\Phi}_I-\Phi_E\|_2^2$ \\
learnable parameters & none \\
\hline
\end{tabular}
\caption{Configuration of the Module $A$.}
\label{tab:supp_a_config}
\end{table}

\paragraph{Sparse Token Alignment Module $A$.}
The module $A$ projects dense RGB teacher tokens into event-visible structural supports. It uses the self-attention maps from the event-side SAM ViT blocks, rather than the deformable attention weights in $H$.

Let $A_E^{l,h} \in \mathbb{R}^{N \times N}$ denote the SAM self-attention map of layer $l$ and head $h$. We aggregate attention maps from selected layers:
\begin{equation}
    S_E =
    \mathrm{Avg}_{l \in \mathcal{S},h}
    \left(A_E^{l,h}\right),
    \quad
    \mathcal{S}=\{2,5,8,11\}.
\end{equation}
A sparse alignment matrix is obtained by row-wise Top-$k$ selection and softmax normalization:
\begin{equation}
    M_E = \mathrm{TopKSoftmax}(S_E).
\end{equation}
Given teacher tokens $\Phi_I$ and event tokens $\Phi_E$, the aligned teacher tokens and alignment loss are
\begin{equation}
    \widetilde{\Phi}_I = M_E \Phi_I,
    \quad
    \mathcal{L}_{\mathrm{align}}
    =
    \frac{1}{N}
    \left\|
    \widetilde{\Phi}_I - \Phi_E
    \right\|_2^2.
\end{equation}
The teacher tokens are detached, and $A$ has no learnable parameters.

\section{Visualization on DSEC and DDD17 Datasets}

We provide additional qualitative results on DDD17 ($260 \times 346$) and DSEC ($480 \times 640$) to examine the zero-shot transfer behavior of our framework. The model is trained only on RGBE samples at $260 \times 346$ resolution and is directly evaluated on both datasets without target-domain fine-tuning. In particular, DSEC introduces an additional cross-resolution setting, as its spatial resolution differs from the training data.

\begin{figure}[!htbp]
  \centering
  \includegraphics[width=\linewidth]{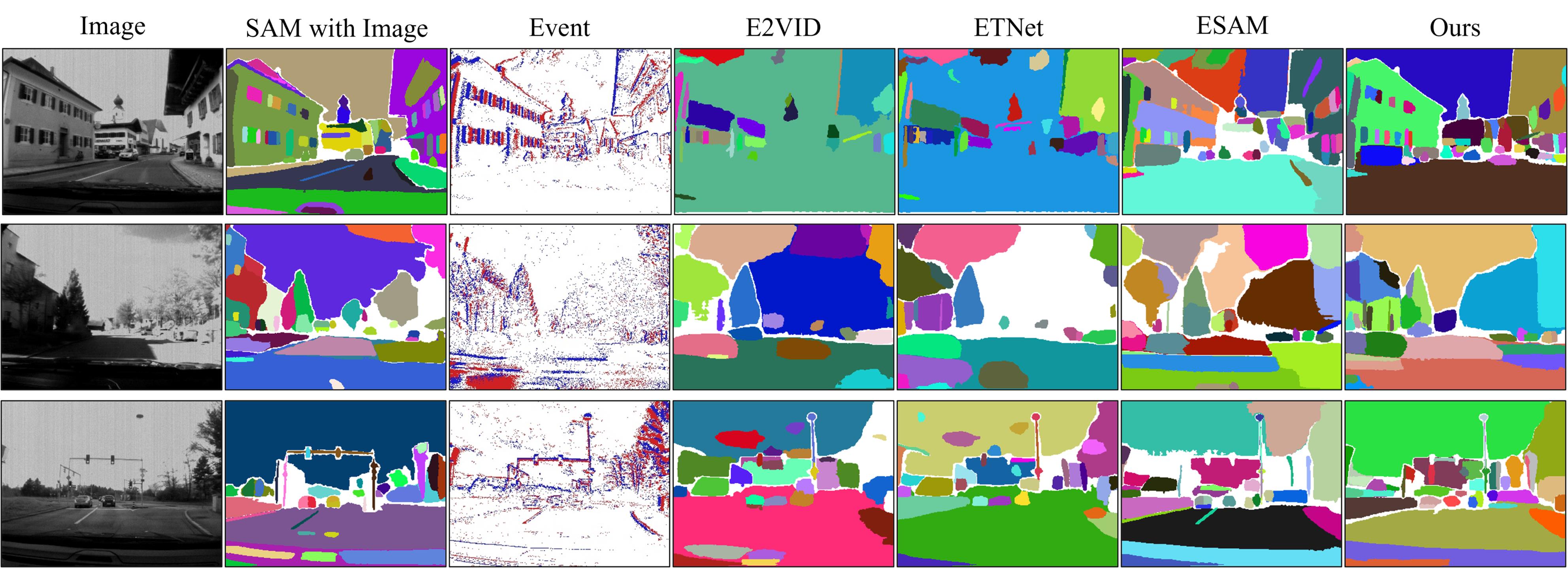}
  \caption{Qualitative comparison on DDD17. Our method produces cleaner masks and preserves object boundaries more stably under dense and irregular event responses.}
  \label{fig:ddd17}
\end{figure}

\textbf{DDD17.}
DDD17 contains outdoor driving scenes with dense and irregular event responses. As shown in Figure~\ref{fig:ddd17}, reconstruction-based methods such as E2VID and ETNet are affected by noisy reconstructed structures, leading to distorted or fragmented masks. ESAM also exhibits regional misclassification in several cases. In comparison, our method better preserves event-induced object contours and produces more coherent instance masks.

\begin{figure}[!htbp]
  \centering
  \includegraphics[width=\linewidth]{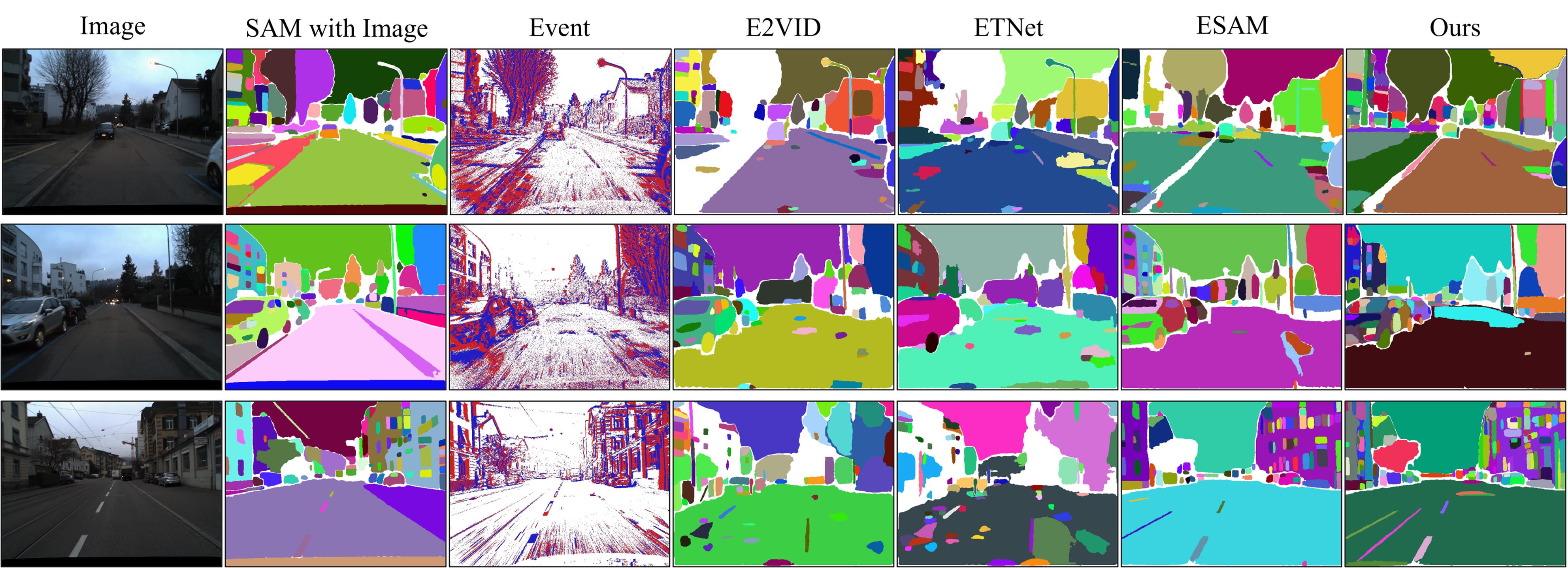}
  \caption{Qualitative comparison on DSEC. Our method shows better qualitative robustness to dense event responses and cross-resolution distribution changes.}
  \label{fig:dsec}
\end{figure}

\textbf{DSEC.}
DSEC has a higher spatial resolution than the training data, which changes the scale and spatial distribution of event responses. As shown in Figure~\ref{fig:dsec}, E2VID and ETNet tend to generate fragmented masks due to noisy reconstructed details, while ESAM may miss valid object regions. Our method maintains more complete object structures and suppresses many isolated noise-induced mask fragments, suggesting stronger qualitative robustness under cross-dataset and cross-resolution evaluation.

\section{Manual Annotation of Degraded Event Samples}

To provide an evaluation independent of RGB-derived SAM pseudo masks, we manually annotate instance masks for 200 degraded RGBE samples using Labelme. For each sample, the event stream is first converted into an event visualization image. Annotators delineate instance boundaries according to visible event contours, and the resulting polygons are rasterized into instance-level masks for evaluation.

\begin{figure}[t]
    \centering
    \includegraphics[width=\linewidth]{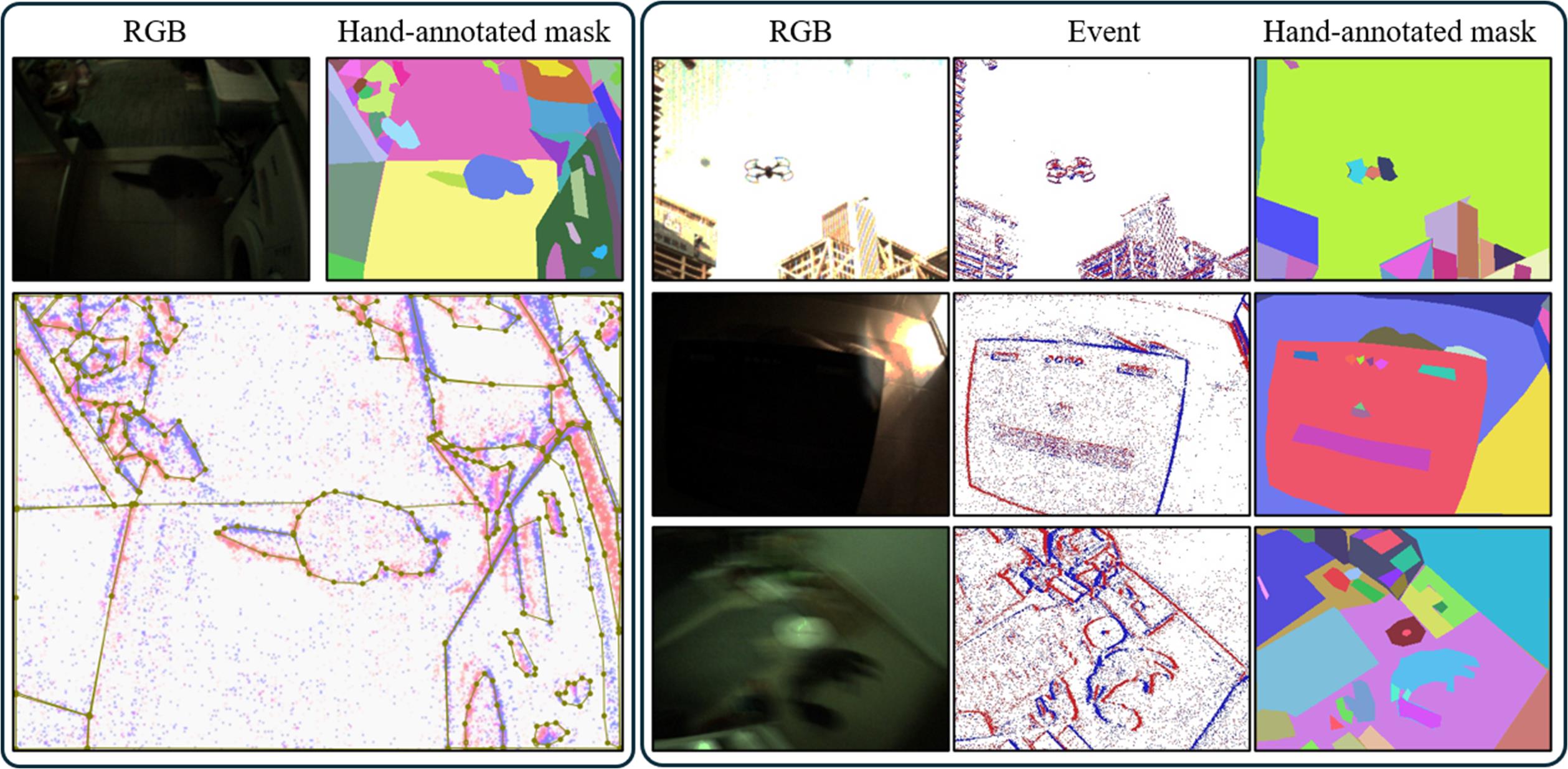}
    \caption{
    Manual event-mask annotation using Labelme.
    Left: a zoomed example of boundary delineation on the event visualization.
    Right: representative degraded cases, each showing the degraded RGB image, event visualization, and manually annotated instance mask.
    }
    \label{fig:supp_labelme_annotation}
\end{figure}

As shown in Figure~\ref{fig:supp_labelme_annotation}, event visualizations are sparse and often contain dense background noise, making instance boundaries ambiguous in degraded scenes. This annotation process is therefore labor-intensive and less stable than RGB mask annotation, especially when weak object contours overlap with background events. These observations further motivate our event-mask-annotation-free setting, where image-domain priors are transferred during training while inference is performed using events alone.

\section{Effect of SAM Backbone Scale}

To evaluate the flexibility and efficiency of our framework, we replace the default SAM-B backbone with SAM variants of different scales and report the results on RGBE. As shown in Table~\ref{tab:supp_backbone_scale}, SAM-H achieves the best mIoU and reaches the highest aIoU together with SAM-L, indicating that a larger backbone can provide a stronger performance upper bound for event-to-SAM transfer. SAM-L also slightly improves over SAM-B, but the gain is modest compared with the increased computational cost. This suggests that backbone scaling is generally beneficial, while the final performance still depends on the compatibility between the event representation and the backbone feature space.

\begin{table}[h]
\centering
\small
\begin{tabular*}{\linewidth}{@{\extracolsep{\fill}}lcccc}
\hline
\textbf{Backbone} & \textbf{Params} & \textbf{mIoU} & \textbf{aIoU} & \textbf{Time} \\
\hline
SAM-B        & 89.6M  & 0.45 & 0.59 & 94.9 ms \\
SAM-L        & 308.2M & \underline{0.46} & \underline{0.60} & 301.7ms \\
SAM-H        & 632.0M & \textbf{0.47} & \textbf{0.60} & 637.2ms \\
SlimSAM-50   & 23.8M  & 0.41 & 0.54 & \underline{62.6 ms} \\
MobileSAM    & 5.7M   & 0.37 & 0.54 & \textbf{22.9 ms} \\
\hline
\end{tabular*} 
\caption{Ablation study on different SAM backbones on RGBE. The best and second-best results are highlighted in \textbf{bold} and \underline{underlined}, respectively.}
\label{tab:supp_backbone_scale}
\end{table}

In terms of efficiency, SAM-B provides a favorable balance between accuracy and inference latency. Compared with SAM-B, SlimSAM-50~\cite{chen2024slimsam} reduces the latency from 94.9 ms to 62.6 ms while maintaining competitive segmentation performance. MobileSAM~\cite{zhang2023faster} further reduces the latency to 22.9 ms, but its mIoU and aIoU drop more noticeably. These results indicate that lightweight SAM variants can substantially improve inference speed, while larger backbones generally favor segmentation accuracy. Therefore, the proposed framework can be adapted to different accuracy-efficiency requirements by selecting an appropriate SAM backbone.

\begin{figure}[t]
    \centering
    \includegraphics[width=\linewidth]{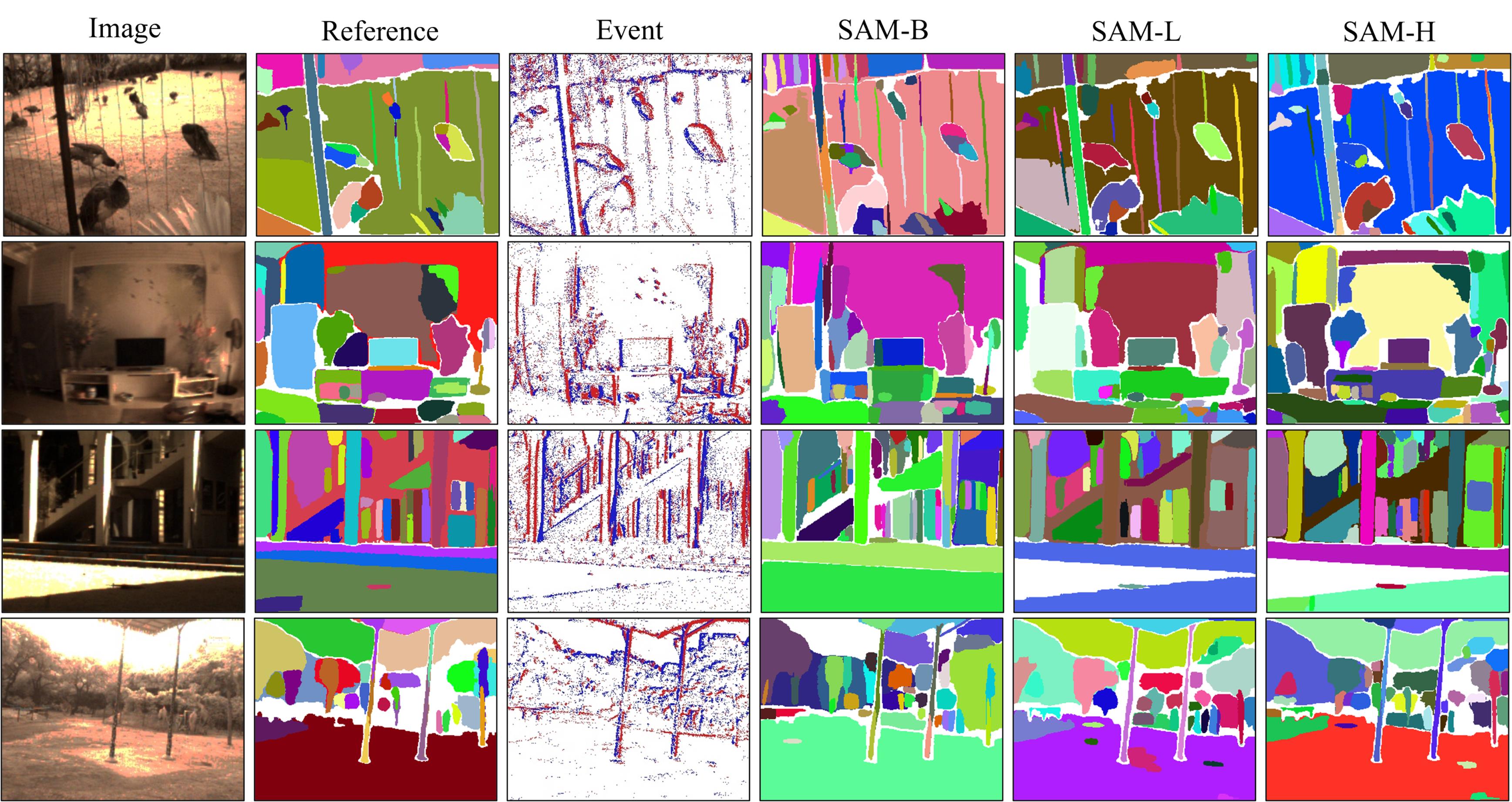}
    \caption{
    Qualitative comparison of different SAM backbones on RGBE.
    From left to right: event visualization, SAM-B, SAM-L, and SAM-H.
    SAM-H generally improves mask completeness and boundary quality, while SAM-B provides a favorable balance between accuracy and efficiency.
    }
    \label{fig:supp_backbone_visual}
\end{figure}

Figure~\ref{fig:supp_backbone_visual} provides qualitative comparisons among SAM-B, SAM-L, and SAM-H. SAM-H generally produces more complete masks and sharper boundaries, consistent with its higher quantitative performance. SAM-L improves mask quality in some cases, but the visual gain over SAM-B is not always significant considering its much higher computational cost. Overall, these observations show that backbone scaling can enhance segmentation, while SAM-B remains a practical choice with a strong accuracy-efficiency balance.

\section{Analytical Motivation for Cross-Modal Knowledge Distillation}
\label{sec:s2}

\subsection{Limitations of Existing Transfer Paradigms}

\textbf{Regularization bias in event-to-image reconstruction.}
Event-to-image reconstruction converts asynchronous events $\mathcal{E}$ into pseudo-intensity images $\hat{I}$ by solving an ill-posed inverse problem:
\begin{equation}
    \hat{I}_{\lambda}
    =
    \arg\min_{I}
    \left(
    \|\mathcal{A}_{\tau}(I)-\mathcal{E}\|_2^2
    +
    \lambda \varphi(I)
    \right),
\end{equation}
where $\mathcal{A}_{\tau}(\cdot)$ denotes an event-consistency operator and $\varphi(I)$ is a spatial regularizer, e.g., Total Variation. Although regularization improves photometric stability, it also tends to favor smooth image structures and may suppress weak high-frequency contours that are important for segmentation.

Let the boundary-gradient energy of an image-like representation $J$ be
\begin{equation}
    \mathcal{B}(J)
    =
    \mathbb{E}_{\mathbf{x}\in\partial O}
    \left[
    \|\nabla J(\mathbf{x})\|
    \right],
\end{equation}
where $\partial O$ denotes object boundaries. With stronger smoothness regularization, reconstructed images often exhibit
\begin{equation}
    \mathcal{B}(\hat{I}_{\lambda})
    \leq
    \mathcal{B}(\hat{I}_{0}),
\end{equation}
where $\hat{I}_{0}$ is dominated by event consistency. This relation is used as an intuitive motivation rather than a strict bound, indicating that reconstruction-based transfer may weaken boundary responses.

\textbf{Semantic bottleneck of reconstruction-oriented latent spaces.}
Some methods distill knowledge through a reconstruction latent space:
\begin{equation}
    \mathcal{F}_{\mathrm{rec}}
    =
    f_{\mathrm{rec}}(\mathcal{E}),
    \qquad
    \hat{I}
    =
    g_{\mathrm{rec}}(\mathcal{F}_{\mathrm{rec}}).
\end{equation}
Since $\mathcal{F}_{\mathrm{rec}}$ is mainly optimized for photometric decoding, it may prioritize appearance recovery over segmentation-relevant event structures. Once contour or geometric cues are weakened in the latent representation, lightweight downstream adapters have limited ability to recover them.

\textbf{Attention dilution in direct ViT adaptation.}
Directly feeding sparse event inputs into a Vision Transformer also introduces token-density mismatch. The patch embedding maps an input patch $x_i$ into
\begin{equation}
    z_i
    =
    x_i W
    +
    P_{\mathrm{pos},i},
\end{equation}
where $W$ is the patch projection matrix and $P_{\mathrm{pos},i}$ is the positional embedding. Since the active event support $S_{\mathcal{E}}$ is much smaller than the full image domain $\Omega$,
\begin{equation}
    |S_{\mathcal{E}}|
    \ll
    |\Omega|,
\end{equation}
many inactive patches satisfy $x_i\approx \mathbf{0}$ and are mainly represented by positional embeddings. Nevertheless, these tokens still participate in global self-attention. For an active query token $i$, the attention normalization contains both event-active and inactive tokens:
\begin{equation}
    \sum_{j\in S_{\mathcal{E}}}
    \exp(q_i^\top k_j/\sqrt{d})
    +
    \sum_{j\notin S_{\mathcal{E}}}
    \exp(q_i^\top k_j/\sqrt{d}).
\end{equation}
When inactive tokens dominate the grid, event-induced structural responses may be diluted by positional or weak-evidence tokens~\cite{noci2022signal}.

\subsection{Connection to the Proposed Framework}

The above limitations motivate our framework at three levels. At the input level, the representation module $P$ avoids dense photometric reconstruction and preserves event-induced structural contours before entering SAM. At the feature level, the spatial prior adaptation module $H$ injects multi-scale event-aware priors into selected frozen SAM blocks, reducing the residual mismatch between sparse event structures and image-pretrained tokens. At the distillation level, the sparse token alignment module $A$ projects dense RGB teacher tokens onto event-visible supports, preventing the student branch from imitating RGB textures and background regions that are weakly observable from events.

Thus, $P$, $H$, and $A$ address three complementary bottlenecks: reconstruction-induced structural loss, feature mismatch in frozen foundation models, and token-density mismatch in cross-modal distillation.

\section{Limitations and Future Work}
\label{sec:s5}

\begin{figure}[t]
  \centering
  \includegraphics[width=\linewidth]{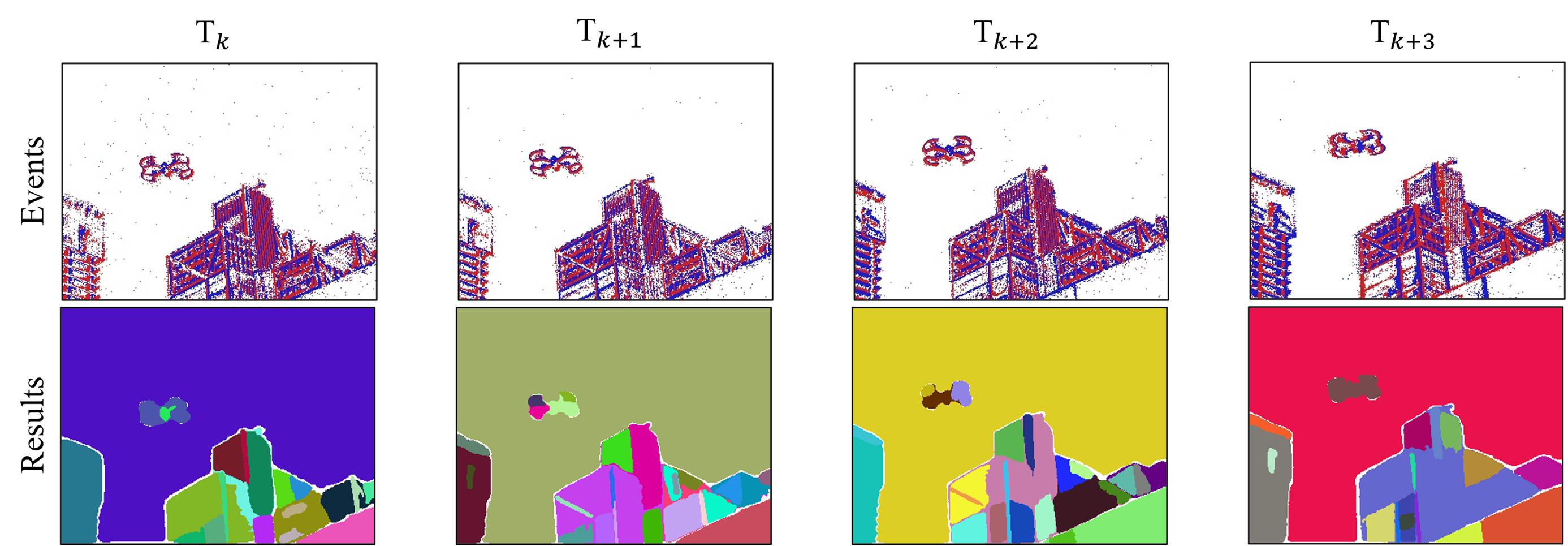} 
  \caption{Failure case illustrating temporal inconsistency. Due to independent single-frame inference, the assigned instance IDs, indicated by different mask colors, may flicker or switch abruptly across consecutive video frames.}
  \label{fig:lim}
\end{figure}

While our framework demonstrates robust event-mask-annotation-free instance segmentation, its single-frame inference design still has limitations in continuous video scenarios. Since each temporal window is processed independently without explicit temporal memory or cross-frame association, the model cannot guarantee consistent instance identities over time. Consequently, as illustrated in Figure~\ref{fig:lim}, the assigned instance IDs may flicker or switch abruptly between consecutive frames. This temporal inconsistency limits the direct application of our method to downstream tasks that require stable long-term object trajectories.

Future work will explore temporal association mechanisms to improve cross-frame consistency while preserving the event-mask-annotation-free setting. Possible directions include introducing lightweight temporal memory, event-flow-based mask propagation, and tracking-by-detection association with mask embeddings. These extensions could stabilize instance IDs across frames without requiring event-level mask supervision.

Beyond temporal consistency, the proposed structure-aware event representation may also serve as a general event-to-foundation-model interface. Since the backbone remains frozen and only lightweight event-side modules are optimized, our framework has the potential to be extended to other ViT-based foundation models and event-based perception tasks, such as monocular depth estimation, object detection, and video-level scene understanding.


\bibliography{aaai2027}

\end{document}